\documentclass[letterpaper]{article}
\usepackage{aaai2027}
\usepackage[hyphens]{url}
\usepackage{graphicx}
\usepackage{natbib}
\usepackage{caption}
\usepackage{booktabs}
\usepackage{multirow}
\usepackage{amsmath}
\usepackage{bbold}
\usepackage{tabularx}
\usepackage[accsupp]{axessibility}
\usepackage{subcaption}
\usepackage{colortbl}
\usepackage{cleveref} 

\newcommand{\tablebf}{\fontseries{b}\selectfont}
\renewrobustcmd{\boldmath}{}
\newrobustcmd{\B}{\tablebf}

\nocopyright

\title{Distribution Matching for Long-tailed Dataset Distillation}
\author{
    Minseok Son, Inyong Koo, and Changick Kim
}
\affiliations{
    School of Electrical Engineering, KAIST, Daejeon, Republic of Korea \\
    \{ksos104, iykoo010, changick\}@kaist.ac.kr
}

\begin{document}

\setcounter{secnumdepth}{2}

\maketitle

\begin{abstract}
Dataset distillation aims to compress a large training set into a compact synthetic subset while retaining its predictive characteristics.
Among dataset distillation methods, trajectory matching (TM) and distribution matching (DM) are two representative paradigms.
Although DM methods achieve competitive performance with higher computational efficiency than TM, their behavior under long-tailed data distributions remains underexplored.
In such settings, class imbalance introduces bias during pretraining and distorts synthetic feature optimization, while the scarcity of tail samples can cause synthetic feature collapse.
We propose Long-Tailed Distribution Matching (LTDM), the first DM-based framework for long-tailed dataset distillation.
LTDM addresses imbalance through two components.
First, Stage-wise Bias Mitigation applies Balanced Softmax during pretraining and Equalization Softmax during distillation to prevent bias propagation.
Second, Imbalance-aware Collapse Suppression introduces augmented initialization and a weighted Real-to-Synthetic Contrastive loss to mitigate feature collapse in tail classes.
Experiments on CIFAR-10-LT, CIFAR-100-LT, and Tiny-ImageNet-LT show that LTDM outperforms existing methods in most settings, with larger margins under severe imbalance, while significantly reducing runtime and memory overhead compared to TM methods.
\end{abstract}

\begin{figure}[!t]
\centering
\begin{minipage}[t]{\linewidth}
    \centering
    \includegraphics[width=0.85\linewidth]{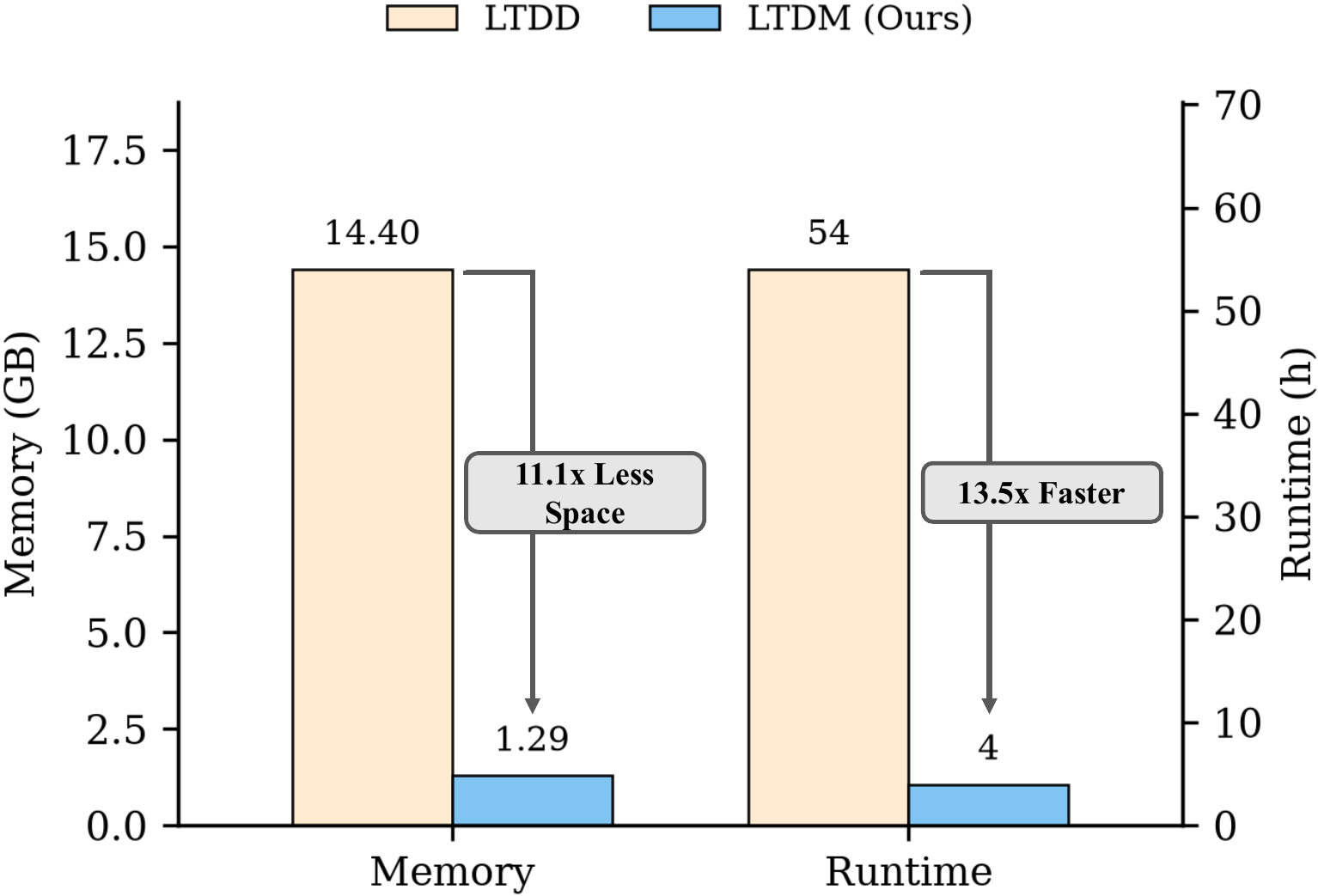}
\end{minipage}
\hfill
\begin{minipage}[t]{\linewidth}
    \centering
    \includegraphics[width=0.8\linewidth]{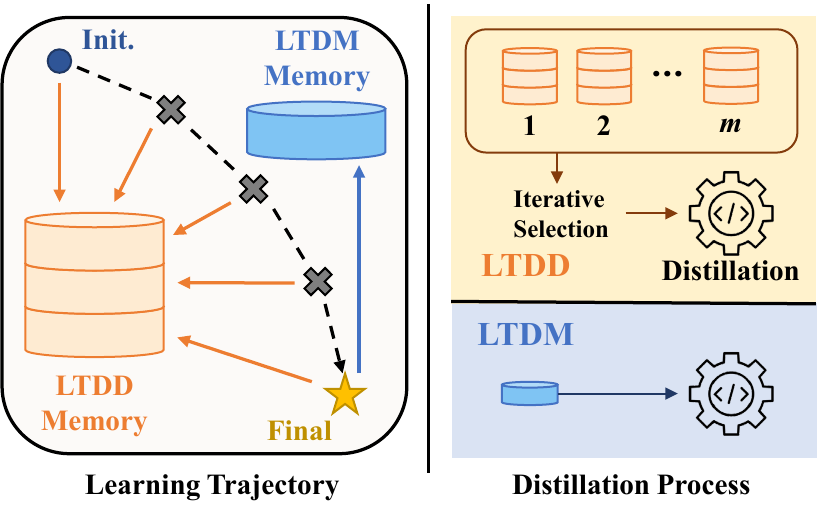}
\end{minipage}
\caption{
Computational cost comparison between LTDD~\cite{ltdd_zhao} and LTDM.
LTDD is based on trajectory matching, which requires storing the full parameter trajectory from $m$ independent pretraining runs and repeatedly performing random trajectory selection during distillation.
LTDM instead adopts distribution matching, requiring only a single pretraining pass and storage of the final model parameters.
This design reduces GPU memory usage by 11.1$\times$ and runtime by 13.5$\times$ compared to LTDD.
}
\label{fig:fig1}
\end{figure}

\section{Introduction}
Dataset distillation aims to compress a large training set into a compact synthetic subset while preserving the discriminative structure of the original data~\cite{ddsurvey_lei}.
Existing approaches encompass a variety of strategies, including trajectory matching (TM) and distribution matching (DM), which align training dynamics or feature statistics between real and synthetic data~\cite{mtt_cazenavette, dm_zhao}.
However, under long-tailed data distributions, severe class imbalance often results in class-wise performance bias in dataset distillation.
Despite this challenge, research on long-tailed dataset distillation has received limited attention.
LTDD~\cite{ltdd_zhao}, the first long-tailed dataset distillation method, addressed this issue within the TM framework and demonstrated strong performance by mitigating imbalance during distillation.

Although effective, TM-based methods are computationally expensive, as they require saving multiple checkpoints during pretraining and repeatedly loading them to train student models during distillation to match the optimization trajectory.
In contrast, DM-based approaches adopt the same two-stage framework but replace trajectory replay with direct alignment of the feature distributions of real and synthetic data, resulting in substantially improved computational and memory efficiency~\cite{dance_zhang} (\Cref{fig:fig1}).
Nevertheless, DM has not been systematically investigated for long-tailed dataset distillation.

In this work, we present Long-tailed Distribution Matching (LTDM), the first DM-based framework for long-tailed dataset distillation.
LTDM consists of two complementary methods: Stage-wise Bias Mitigation (SBM) and Imbalance-aware Collapse Suppression (ICS).

SBM is designed to mitigate bias propagation across both the pretraining and distillation stages.
In the pretraining stage, Balanced Softmax (BS)~\cite{bs_ren} alleviates the bias that pushes real features of tail classes toward the decision boundary, leading to a more stable and well-separated feature distribution.
In the distillation stage, we introduce Equalization Softmax (ES), which counteracts the effect of biased classifier weights on gradient updates, thereby encouraging synthetic features to align with the real feature distribution.
By jointly applying BS and ES, SBM effectively breaks the chain of bias propagation from imbalanced real data to synthetic data.

Furthermore, we identify a collapse issue that existing DM methods suffer from under a long-tailed distribution.
When the number of real samples in tail classes is smaller than the required number of synthetic samples, some synthetic instances must be initialized from duplicated real samples, which leads to collapse in the feature space.
To address this problem, ICS employs augmented initialization for tail samples and a weighted Real-to-Synthetic Contrastive (wRSC) loss to prevent synthetic feature collapse and encourage synthetic features to spread more diversely within the real feature distribution.

Extensive experiments on CIFAR-10-LT, CIFAR-100-LT, and Tiny-ImageNet-LT demonstrate that LTDM outperforms existing dataset distillation methods in most settings, with larger margins under severe imbalance.
We further provide comprehensive analyses validating the effectiveness, scalability, and efficiency of the proposed method.

Our contributions are summarized as follows:
\begin{itemize}
    \item We propose LTDM, the first distribution matching–based framework for long-tailed dataset distillation.
    \item We introduce SBM, which prevents imbalance-induced bias propagation via BS in pretraining and ES in distillation, and ICS to address synthetic feature collapse in tail classes through augmented initialization and the wRSC loss.
    \item Our method achieves superior performance with drastically improved efficiency, reducing runtime and memory overhead compared to prior TM-based methods.
\end{itemize}

\section{Related works}
\label{sec:relworks}

\subsection{Long-tailed recognition}
Long-tailed recognition studies classification under highly imbalanced data distributions, where a few head classes dominate the training data while numerous tail classes have only limited samples.
This imbalance often leads to biased model predictions, motivating extensive research into bias mitigation~\cite{rebalancing_he, rebalancing_buda}.
Resampling-based approaches modify the data sampling process to mitigate the imbalance in the number of samples exposed to the model during training~\cite{resampling_mohammed}.
In oversampling methods~\cite{smote_chawla, oversampling_zheng}, tail class samples are more frequently presented to the model by adjusting the sampling rate, while undersampling techniques~\cite{undersampling_liu, undersampling_lin} reduce the number of head class samples.
Both approaches balance class distributions within each batch to alleviate model bias.

Subsequently, the research paradigm has shifted toward reformulating the training objective.
Re-weighting methods~\cite{focal_lin, cb_cui} assign adaptive weights to the loss function, where the weights are typically derived from the number of samples per class.
Meanwhile, logit adjustment methods~\cite{logitadjust_menon, bs_ren, ldam_cao, bcl_zhu, dbm_son} directly modify the model’s output logits.
In summary, long-tailed recognition methods aim to enhance overall accuracy while minimizing the performance disparity across classes.

\subsection{Dataset distillation}
Dataset distillation aims to condense a large-scale dataset into a small synthetic dataset such that a model trained on the synthetic data achieves performance comparable to one trained on the original dataset.
Existing methods can be broadly categorized into trajectory matching (TM)~\cite{mtt_cazenavette, dc_zhao, pad_li, edf_wang, mct_zhong, datm_guo}, and distribution matching (DM)~\cite{cafe_wang, dm_zhao, m3d_zhang, dance_zhang, optical_cui, wasserstein_liu}, with recent works exploring decoupled distillation frameworks~\cite{sre2l_yin, gvbsm_shao, edc_shao}.

TM, first introduced by \citet{mtt_cazenavette}, matches training dynamics between real and synthetic data and has inspired follow-up works that advanced the field~\cite{pad_li,edf_wang,mct_zhong}.
However, TM requires training an expert model to record optimization trajectories and a student model to match them, incurring substantial computational and memory overhead.

DM instead aligns feature distributions of real and synthetic data, enabling efficient optimization without unrolling long trajectories~\cite{cafe_wang, dm_zhao, m3d_zhang}.
Recent approaches~\cite{dance_zhang, optical_cui, wasserstein_liu} incorporate trained models into distribution matching, preserving efficiency while improving performance.

Similar to other data-driven paradigms, dataset distillation is also affected by data imbalance.
LTDD~\cite{ltdd_zhao} addresses this by adopting strategies similar to Balanced Softmax~\cite{bs_ren} to mitigate parameter discrepancies between expert and student networks, showing the feasibility of handling long-tailed data in trajectory matching.
However, this problem remains unexplored within the more efficient DM framework.
In this paper, we propose the first DM-based approach for the long-tailed setting, grounded in theoretical analysis to achieve superior performance.

Recently, decoupled and feature statistics matching-based distillation frameworks have demonstrated competitive performance \cite{adsa_jiang, uniltdd_cui}.
However, due to differences in backbone architectures and experimental settings, a fair comparison with these methods is not feasible.
Therefore, we report the comparison with these methods separately in \cref{tab:recent_cifar10}.

\section{Methods}
\label{sec:methods}
\subsection{Preliminaries}
Dataset distillation aims to condense the information from a large real dataset $D^\text{R}=\{(x^\text{R}_{i}, y^\text{R}_{i})\}^{N^\text{R}}_{i=1}$ into a compact synthetic dataset $D^\text{S}=\{(x^\text{S}_{j}, y^\text{S}_{j})\}^{N^\text{S}}_{j=1}$, where $N^\text{R}$ and $N^\text{S}$ denote the number of samples in real and synthetic dataset, respectively.
In the long-tailed settings, the real dataset exhibits a significant class imbalance, denoted as $N^\text{R}_0 > N^\text{R}_1 > \cdots > N^\text{R}_{C-1}$ and $N^\text{R}_0 \gg N^\text{R}_{C-1}$, where $y \in \{0, 1, \cdots, C-1\}$.  
In contrast, the synthetic dataset is typically balanced, such that $N^\text{S}_0 = N^\text{S}_1 = \cdots = N^\text{S}_{C-1}$.
The goal of dataset distillation is to construct a synthetic dataset that minimizes the performance gap between models trained on real and synthetic data.
DM methods achieve this by aligning the feature distributions of real and synthetic data in the embedding space.

Following recent advances in DM methods~\cite{dance_zhang, optical_cui, wasserstein_liu}, we leverage a model trained on real data to optimize the synthetic data.
In the pretraining stage, the model is trained using the cross-entropy (CE) loss, and the resulting parameters are preserved for the subsequent stage.
During distillation, the pretrained model is frozen, while the synthetic data are updated based on distribution matching and classification losses.

In many prior works~\cite{idm_zhao, dream_liu, dance_zhang}, the DM loss $L_\text{DM}$ is defined as the distance between the centroids of the real and synthetic feature distributions for each class $c$:
\begin{equation}
\label{eq:dm}
    L_\text{DM}(c)=\left\| \frac{1}{N^\text{R}_c}\sum_j^{N^\text{R}_c}\tilde{f}^\text{R}_j - \frac{1}{N^\text{S}_c}\sum_i^{N^\text{S}_c}\tilde{f}^\text{S}_i \right\|^2,
\end{equation}
where $\tilde{f}^\text{S}_i$ and $\tilde{f}^\text{R}_j$ denote synthetic and real features, respectively.

For the classification loss, we use the CE loss defined as follows:
\begin{equation}
\label{eq:ce}
    L_\text{CE}(x,y)=-\log\frac{\exp(z_y)}{\sum_k\exp(z_k)},
\end{equation}
where $z_c$ denotes a logit value for class $c$.
The total distillation objective is defined as the combination of these two losses:
\begin{equation}
\label{eq:total_loss}
    L_\text{Total}=\frac{1}{C}\sum_c L_\text{DM}(c)+\frac{1}{N^\text{S}}\sum_{i}L_\text{CE}(x^\text{S}_i,y^\text{S}_i).
\end{equation}

\begin{figure}[t]
    \centering
    \includegraphics[width=0.95\linewidth]{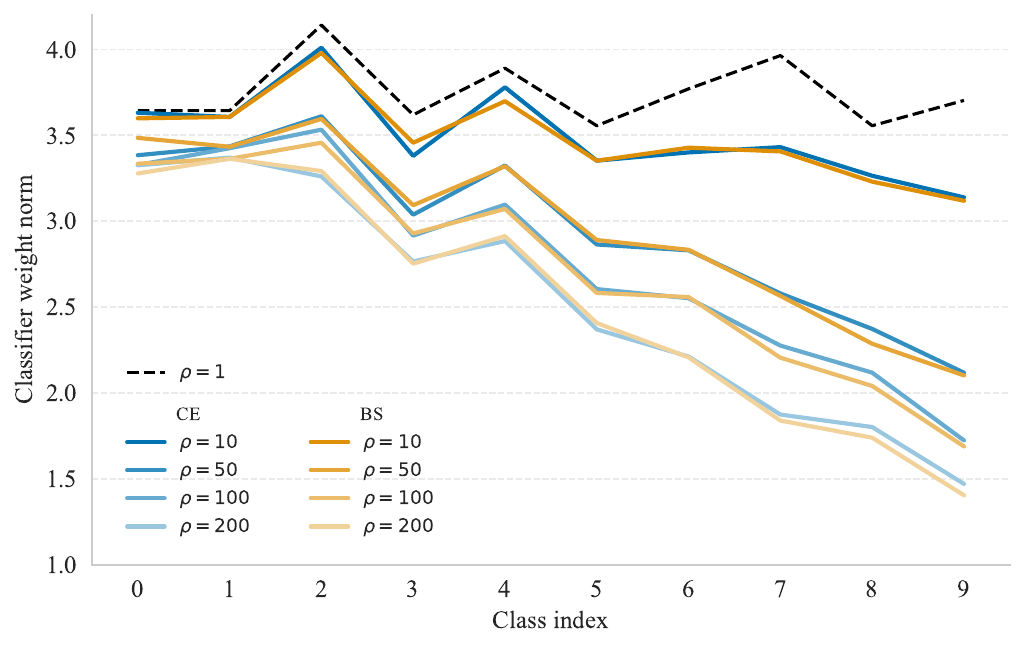}
    \caption{Norm of classifier weights trained with different imbalance factors $\rho$ ($\rho=1$ denotes that dataset is balanced). Class 0 and class 9 indicate the classes with the most and least samples, respectively.}
    \label{fig:motivation}
\end{figure}

\subsection{Motivation}
\label{sec:motivation}
\Cref{fig:motivation} illustrates the classifier weight norms of models trained on CIFAR-10-LT under varying imbalance factors, plotted against class indices.
We observe that the classifier weight norms decrease sharply for tail classes, not only in models trained with the standard CE loss but also in those trained with the BS loss~\cite{bs_ren}.
Although the BS loss compensates for class frequency in the softmax logits by effectively amplifying the gradients of tail classes and pushing their features away from the decision boundary, it does not address the imbalance in classifier weight norms caused by infrequent updates due to limited data.
This disparity in classifier weight norms subsequently induces biased updates for synthetic samples during the distillation stage.
To address this, we propose an Equalization Softmax (ES) loss, which mitigates the influence of biased classifier weights during synthetic feature optimization.

\subsection{Theoretical analysis}
\label{sec:theory}
We analyze the biased optimization arising from the two stages of distribution matching from the gradient perspective.
The analysis shows that the two stages require logit adjustments in opposite directions: the classifier is optimized during pretraining, where tail-class updates must be amplified, but frozen during distillation, where its influence on tail-class synthetic features must be suppressed.

\subsubsection{Gradient with respect to logits.}
For an input $x$ with label $y$, let $z_j$ denote the logit for class $j$.
The softmax probability for class $c$ is
\begin{equation}
    s_c=\frac{\exp(z_c)}{\sum_j\exp(z_j)}.
\end{equation}
The cross-entropy loss can be written as
\begin{equation}
    L_\text{CE}(x,y)=-\log s_y=-z_y+\log\sum_j\exp(z_j).
\end{equation}
Differentiating with respect to $z_k$ gives
\begin{equation}
\label{eq:logit_grad}
    \frac{\partial L_\text{CE}}{\partial z_k}=-\mathbb{1}[k=y]+\frac{\exp(z_k)}{\sum_j\exp(z_j)}=s_k-\mathbb{1}[k=y],
\end{equation}
and the derivative of the softmax probability with respect to the logits is
\begin{equation}
\label{eq:softmax_jac}
    \frac{\partial s_c}{\partial z_k}=s_c\left(\mathbb{1}[c=k]-s_k\right).
\end{equation}

We consider class-dependent logit adjustment of the form
\begin{equation}
\label{eq:adj}
    L_\text{adj}(x,y)=-\log\frac{\exp(z_y+\pi_y)}{\sum_j\exp(z_j+\pi_j)},
\end{equation}
with the adjusted softmax probability
\begin{equation}
    \tilde{s}_k=\frac{\exp(z_k+\pi_k)}{\sum_j\exp(z_j+\pi_j)}.
\end{equation}
Since $\pi_k$ is a constant, $\partial(z_k+\pi_k)/\partial z_k=1$, and therefore
\begin{equation}
\label{eq:adj_logit_grad}
    \frac{\partial L_\text{adj}}{\partial z_k}=\tilde{s}_k-\mathbb{1}[k=y].
\end{equation}
Logit adjustment thus preserves the form of the gradient and only replaces $s_k$ with $\tilde{s}_k$.
Moreover, since $\pi_c$ enters $\tilde{s}_c$ in the same way as $z_c$, \cref{eq:softmax_jac} yields
\begin{equation}
\label{eq:pi_sens}
    \frac{\partial \tilde{s}_c}{\partial \pi_c}=\tilde{s}_c\left(1-\tilde{s}_c\right)>0.
\end{equation}
The following subsections apply the chain rule to \cref{eq:logit_grad,eq:adj_logit_grad} with respect to the variable optimized in each stage.

\subsubsection{Model bias induced by imbalanced data.}
During pretraining, the logit is given by $z_k=w^\top_k\phi(x)$, where $w_k$ is the classifier weight for class $k$ and $\phi(x)$ is the feature representation.
Since only $z_c$ depends on $w_c$,
\begin{equation}
    \frac{\partial z_k}{\partial w_c}=\mathbb{1}[k=c]\,\phi(x).
\end{equation}
Applying the chain rule to \cref{eq:logit_grad}, the sum over $k$ reduces to a single term:
\begin{equation}
\label{eq:ce_grad}
\begin{aligned}
    \frac{\partial L_\text{CE}(x,y)}{\partial w_c}
    &=\sum_k\left(s_k-\mathbb{1}[k=y]\right)\mathbb{1}[k=c]\,\phi(x)\\
    &=\left(s_c-\mathbb{1}[c=y]\right)\phi(x).
\end{aligned}
\end{equation}
For a sample of class $c$, i.e., $y=c$, the negative gradient $(1-s_c)\phi(x)$ pulls $w_c$ toward the feature of that sample, whereas samples of other classes push $w_c$ away by $s_c\phi(x)$.
We focus on the former, which determines how strongly each class weight is aligned with its own samples.
Aggregating over all samples from class $c$, the class-wise gradient contribution to $w_c$ becomes
\begin{equation}
    g_{w_c}=\sum_{i:y_i=c}\frac{\partial L_\text{CE}(x_i,c)}{\partial w_c}=\sum_{i:y_i=c}\left(s^{(i)}_c-1\right)\phi(x_i),
\end{equation}
which can be rewritten as
\begin{equation}
\label{eq:ce_grad_total}
    g_{w_c}=N^\text{R}_c\cdot \mathbb{E}_{x|y=c}\left[\left(s_c-1\right)\phi(x)\right].
\end{equation}
To relate the magnitude of $g_{w_c}$ to the class size, we define the alignment ratio
\begin{equation}
\label{eq:align}
    \xi_c=\frac{\left\Vert\sum_{i:y_i=c}\left(s^{(i)}_c-1\right)\phi(x_i)\right\Vert}{\sum_{i:y_i=c}\left(1-s^{(i)}_c\right)\Vert\phi(x_i)\Vert}\in[0,1],
\end{equation}
which follows from the triangle inequality and equals one when all per-sample gradients point in the same direction.
The gradient norm can then be written as
\begin{equation}
    \Vert g_{w_c}\Vert=\xi_c N^\text{R}_c\cdot\mathbb{E}_{x|y=c}\left[\left(1-s_c\right)\Vert\phi(x)\Vert\right].
\end{equation}
Under the assumption that the class-conditional feature norms and confidence statistics are of comparable scale across classes during the early stage of training, i.e.,
\begin{equation}
    \mathbb{E}_{x|y=c}\left[\left(1-s_c\right)\Vert\phi(x)\Vert\right] \approx \kappa \quad \text{for all }c,
\end{equation}
we obtain the approximation
\begin{equation}
    \Vert g_{w_c}\Vert \approx \xi_c N^\text{R}_c\kappa.
\end{equation}
When $\xi_c$ is comparable across classes, the class-wise gradient magnitude is approximately proportional to $N^\text{R}_c$.
This implies that head classes tend to contribute larger cumulative updates to their classifier weights than tail classes.
As a result, under long-tailed training, the classifier can become biased toward head classes, yielding disproportionately stronger optimization for frequent classes and weaker optimization for rare classes.

To mitigate this effect, we apply the logit adjustment in \cref{eq:adj}.
By \cref{eq:adj_logit_grad}, the gradient with respect to $w_c$ becomes
\begin{equation}
    \frac{\partial L_\text{adj}(x,y)}{\partial w_c} = \left(\tilde{s}_c-\mathbb{1}[c=y]\right)\phi(x),
\end{equation}
and its magnitude for a sample of class $c$ is $(1-\tilde{s}_c)\Vert\phi(x)\Vert$.
From \cref{eq:pi_sens}, for fixed logits,
\begin{equation}
    \frac{\partial \left(1-\tilde{s}_c\right)}{\partial \pi_c}=-\tilde{s}_c\left(1-\tilde{s}_c\right)<0,
\end{equation}
so decreasing $\pi_c$ increases the magnitude of the corrective update for class $c$.
Hence, assigning smaller logit adjustments to tail classes partially compensates for their weaker cumulative updates under imbalanced sampling.

We adopt a weighted version of the class-dependent adjustment factor introduced by Balanced Softmax (BS)~\cite{bs_ren}, which is based on the logarithm of the class sample frequency, defined as follows:
\begin{equation}
\label{eq:pi_bs}
    \pi_c=\gamma \log\left(\frac{N^\text{R}_c}{\sum_j N^\text{R}_j}\right).
\end{equation}
Since $\pi_c$ increases with class frequency, this choice counteracts the majority-class bias identified above.
However, as shown in \cref{fig:motivation}, this compensation does not equalize the classifier weight norms, which motivates an additional correction in the distillation stage.

\subsubsection{Bias propagation on synthetic data optimization.}
In the distillation stage, the pretrained classifier is frozen while only synthetic data are optimized via the distribution matching loss and the classification loss.
As discussed in the previous subsection, training on long-tailed data causes the classifier to receive disproportionately larger cumulative updates for head classes, resulting in biased classifier weights.

For a synthetic feature $\tilde{f}^\text{S}$, the logit is $z_k=w^\top_k\tilde{f}^\text{S}$ with $w_k$ fixed.
Unlike the classifier weight $w_c$, which affects only $z_c$, the synthetic feature affects every logit:
\begin{equation}
    \frac{\partial z_k}{\partial \tilde{f}^\text{S}}=w_k \quad \text{for all }k.
\end{equation}
Applying the chain rule to \cref{eq:logit_grad}, the gradient with respect to the synthetic feature is
\begin{equation}
\label{eq:feat_grad}
    \frac{\partial L_\text{CE}(x,y)}{\partial \tilde{f}^\text{S}} = \sum_k \left(s_k-\mathbb{1}[k=y]\right) w_k,
\end{equation}
where all class weights contribute to the update.
Separating the term for the target class, the negative gradient becomes
\begin{equation}
\label{eq:pull_push}
    -\frac{\partial L_\text{CE}}{\partial \tilde{f}^\text{S}} = \left(1-s_y\right)w_y-\sum_{k\neq y}s_k w_k,
\end{equation}
in which the first term pulls the synthetic feature toward the target class weight and the second term pushes it away from the weights of the other classes.
Aggregating the gradients over the synthetic samples belonging to class $c$ yields
\begin{equation}
\label{eq:feat_grad_total}
    g_{\tilde{f}^\text{S}_c} = N^\text{S}_c \cdot \sum_k w_k\, \mathbb{E}_{x|y=c}\left[s_k-\mathbb{1}[k=c]\right],
\end{equation}
where $\tilde{f}^\text{S}_c$ represents the synthetic features of class $c$.

From \cref{eq:feat_grad}, the feature update direction is directly determined by the classifier weights.
By the triangle inequality, the gradient magnitude is bounded by
\begin{equation}
    \left\| \frac{\partial L_\text{CE}}{\partial \tilde f^\text{S}} \right\| \le \sum_k \left|s_k-\mathbb{1}[k=y]\right|\Vert w_k\Vert.
\end{equation}
Since $\sum_{k\neq y}s_k=1-s_y$, the coefficients in the bound satisfy
\begin{equation}
\label{eq:coef_sum}
    \sum_k \left|s_k-\mathbb{1}[k=y]\right| = 2\left(1-s_y\right).
\end{equation}
The strength and direction of feature updates are therefore scaled by the classifier weight norms.
For a synthetic sample of a tail class, the pull term in \cref{eq:pull_push} scales with the small norm $\Vert w_y\Vert$, whereas the push term scales with the large norms of head-class weights.
Since the synthetic images $x^\text{S}$ are updated through $\partial L_\text{CE}/\partial x^\text{S}=(\partial\tilde{f}^\text{S}/\partial x^\text{S})^\top\,\partial L_\text{CE}/\partial \tilde{f}^\text{S}$, this bias is transferred to the synthetic images through the frozen feature extractor.
Consequently, synthetic data are updated according to the skewed decision regions induced by the pretrained classifier.

To mitigate this bias propagation, we propose Equalization Softmax (ES).
Because the classifier is frozen, its bias cannot be corrected in this stage.
Instead, the logit adjustment should reduce the influence of the biased classifier on the updates of tail-class synthetic features.
With the adjustment in \cref{eq:adj}, the coefficient sum in \cref{eq:coef_sum} becomes $2(1-\tilde{s}_y)$, and by \cref{eq:pi_sens}, for fixed logits,
\begin{equation}
    \frac{\partial \left(1-\tilde{s}_y\right)}{\partial \pi_y}=-\tilde{s}_y\left(1-\tilde{s}_y\right)<0.
\end{equation}
The gradient norm is thus at most $2(1-\tilde{s}_y)\max_k\Vert w_k\Vert$, so a larger $\pi_y$ reduces the classifier-driven update on the synthetic feature.
Since tail classes require a larger adjustment, $\pi_c$ should decrease with the class size, which is the opposite direction of \cref{eq:pi_bs}:
\begin{equation}
\label{eq:pi_es}
    \pi_c=-\gamma \log\left(\frac{N^\text{R}_c}{\sum_j N^\text{R}_j}\right).
\end{equation}
Under \cref{eq:pi_es}, the adjusted probabilities of head classes become smaller for a tail-class sample, which also reduces the push coefficients $\tilde{s}_k$ of head-class weights in \cref{eq:pull_push}.

Moreover, prior work on long-tailed recognition~\cite{decoupling_kang} suggests that the classifier is a major source of imbalance-induced bias.
Therefore, reducing the classifier-induced bias while enforcing alignment with the real feature distribution through $L_\text{DM}$ allows synthetic features to better approximate the real class distributions, as verified in \cref{fig:syn_real_dist}.

\begin{figure*}[!t]
    \centering
    \includegraphics[width=\textwidth]{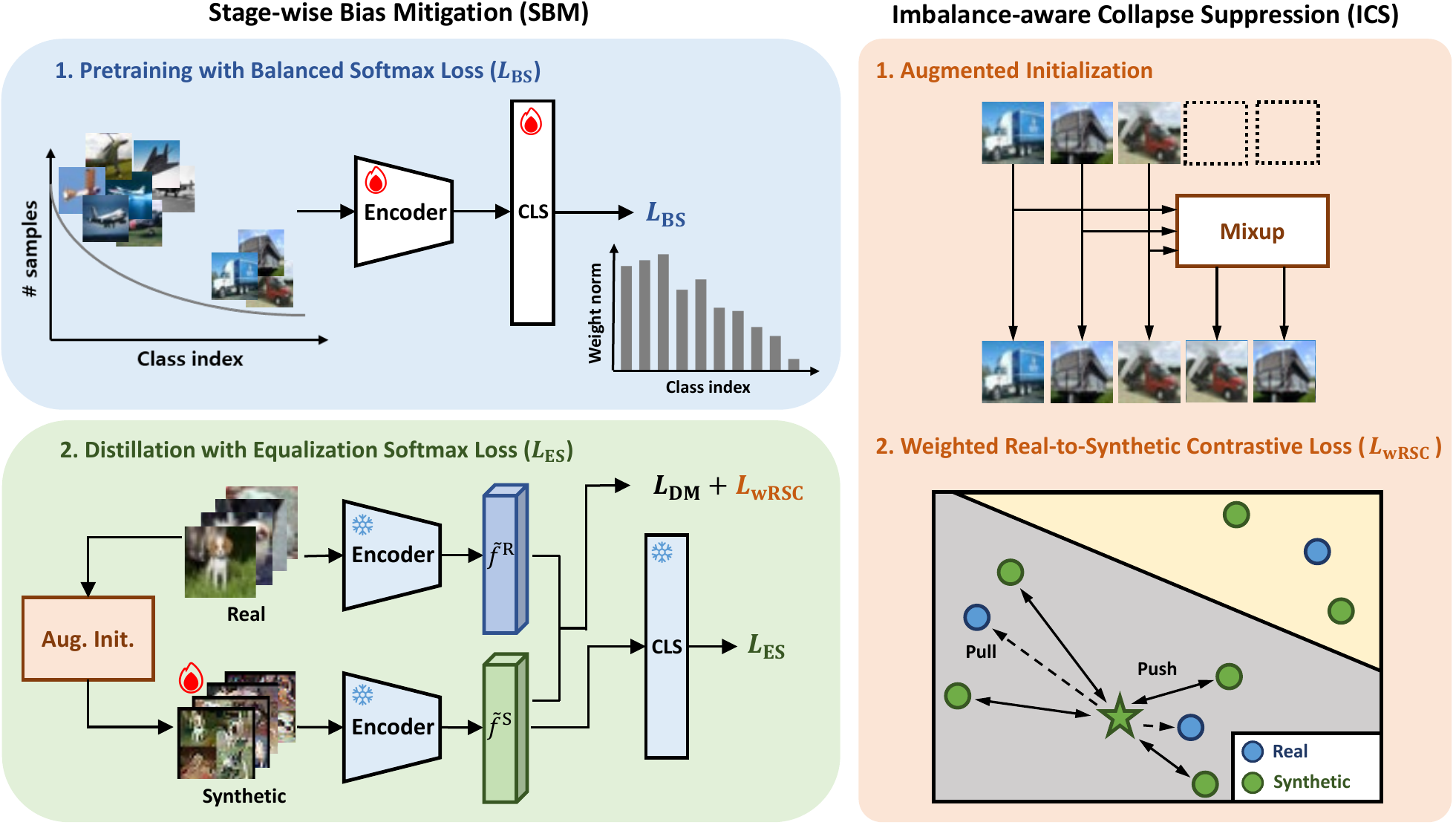}
    \caption{Overall framework of LTDM. Bias mitigation is applied in a stage-wise manner, incorporating the BS loss~\cite{bs_ren} during pretraining and the ES loss during distillation. ICS mitigates the synthetic feature collapse in the distillation stage, by introducing augmented initialization and the wRSC loss.}
    \label{fig:overall}
\end{figure*}

\subsection{Long-tailed distribution matching (LTDM)}
LTDM framework introduces two key components: Stage-wise Bias Mitigation (SBM) and Imbalance-aware Collapse Suppression (ICS).
SBM reduces imbalance-induced bias in a stage-wise manner.
Meanwhile, ICS prevents the feature-level collapse of synthetic data in tail classes. 
The overall framework is illustrated in \cref{fig:overall}.

\subsubsection{Stage-wise Bias Mitigation (SBM).}
SBM applies logit adjustments in opposite directions during pretraining and distillation, following the analysis in \cref{sec:theory}.
During pretraining, tail classes receive weaker cumulative updates due to their limited samples, which biases the decision boundary toward tail classes.
To counteract this, we adopt the BS loss~\cite{bs_ren}, which instantiates \cref{eq:adj} with $\pi_c$ in \cref{eq:pi_bs}:
\begin{equation}
\label{eq:bs}
L_\text{BS}(x,y;\gamma)=-\log\frac{\exp(z_y+\gamma\log p_y)}{\sum_k \exp(z_k+\gamma\log p_k)},
\end{equation}
where $p_c=N^\text{R}_c/\sum_j N^\text{R}_j$ and $\gamma$ controls the strength of the adjustment.

However, the classifier weight norms remain imbalanced after BS pretraining (\cref{fig:motivation}), and the frozen classifier scales the updates of synthetic features (\cref{eq:feat_grad}).
To suppress this influence, we introduce the Equalization Softmax (ES) loss, which instantiates \cref{eq:adj} with $\pi_c$ in \cref{eq:pi_es}:
\begin{equation}
\label{eq:es}
L_\text{ES}(x,y;\gamma)=-\log\frac{\exp(z_y-\gamma\log p_y)}{\sum_k \exp(z_k-\gamma\log p_k)}.
\end{equation}
ES reduces the classifier-driven update for tail-class synthetic features, so that their alignment is governed more by $L_\text{DM}$.

\begin{table*}[t]
\centering
\caption{Comparison on CIFAR-10-LT under different IF and IPC settings. $\dagger$ indicates methods evaluated under our reimplemented experimental setup. The best accuracies are highlighted in \B{bold}.}
\resizebox{\textwidth}{!}{
\begin{tabularx}{1.4\linewidth}{l|>{\centering\arraybackslash}X
                                >{\centering\arraybackslash}X
                                >{\centering\arraybackslash}X|
                                >{\centering\arraybackslash}X
                                >{\centering\arraybackslash}X
                                >{\centering\arraybackslash}X|
                                >{\centering\arraybackslash}X
                                >{\centering\arraybackslash}X
                                >{\centering\arraybackslash}X|
                                >{\centering\arraybackslash}X
                                >{\centering\arraybackslash}X
                                >{\centering\arraybackslash}X}
\toprule
\multirow{2}{*}{Dataset} & \multicolumn{12}{c}{CIFAR-10-LT} \\
\cmidrule(lr){2-13}
& \multicolumn{3}{c|}{$\rho=$10} & \multicolumn{3}{c|}{$\rho=$50} & \multicolumn{3}{c|}{$\rho=$100} & \multicolumn{3}{c}{$\rho=$200} \\
\midrule
IPC & 10 & 20 & 50 & 10 & 20 & 50 & 10 & 20 & 50 & 10 & 20 & 50 \\
\midrule
Random & 32.5$\pm$2.2 & 39.6$\pm$0.9 & 51.9$\pm$1.5 & 33.2$\pm$0.4 & 42.0$\pm$1.3 & 51.6$\pm$1.3 & 34.4$\pm$2.0 & 41.4$\pm$0.7 & 52.6$\pm$0.5 & 32.5$\pm$0.8 & 42.2$\pm$1.1 & 49.9$\pm$1.4 \\
DC~\cite{dc_zhao} & 37.9$\pm$0.9 & 38.5$\pm$0.9 & 37.4$\pm$1.4 & 37.3$\pm$0.9 & 38.8$\pm$1.0 & 35.8$\pm$1.2 & 36.7$\pm$0.8 & 38.1$\pm$1.0 & 35.3$\pm$1.4 & 35.6$\pm$0.8 & 35.7$\pm$0.9 & 33.3$\pm$1.4 \\
MTT~\cite{mtt_cazenavette} & 58.0$\pm$0.8 & 59.5$\pm$0.4 & 62.0$\pm$0.9 & 45.8$\pm$1.4 & 49.9$\pm$0.8 & 53.6$\pm$0.5 & 37.7$\pm$0.6 & 41.6$\pm$1.1 & 47.8$\pm$1.1 & -- & 22.6$\pm$1.0 & 23.9$\pm$0.8 \\
DATM~\cite{datm_guo} & 57.2$\pm$0.4 & 60.4$\pm$0.2 & 66.7$\pm$0.6 & 41.6$\pm$0.2 & 43.4$\pm$0.3 & 50.3$\pm$0.2 & 37.3$\pm$0.4 & 38.9$\pm$0.1 & 44.3$\pm$0.1 & -- & 34.8$\pm$0.1 & 40.1$\pm$0.2 \\
LTDD \cite{ltdd_zhao}& 58.1$\pm$0.3 & 63.0$\pm$1.0 & 70.5$\pm$0.4 & 54.2$\pm$1.0 & 59.4$\pm$0.7 & 65.8$\pm$0.2 & 53.4$\pm$1.0 & 58.2$\pm$0.6 & 64.0$\pm$0.9 & 52.2$\pm$0.6 & 56.6$\pm$0.4 & 62.3$\pm$0.3 \\
\midrule
IDM~\cite{idm_zhao} & 54.8$\pm$0.4 & 57.1$\pm$0.3 & 60.1$\pm$0.3 & 51.9$\pm$0.7 & 53.3$\pm$0.6 & 56.1$\pm$0.4 & 49.8$\pm$0.6 & 50.9$\pm$0.5 & 53.1$\pm$0.4 & 47.0$\pm$0.5 & 48.1$\pm$0.5 & 49.9$\pm$0.3 \\
DANCE$^\dagger$~\cite{dance_zhang} & \B{69.6$\pm$0.2} & 71.0$\pm$0.2 & 71.9$\pm$0.3 & 65.6$\pm$0.2 & 66.6$\pm$0.4 & 66.4$\pm$0.5 & 63.9$\pm$0.3 & 63.6$\pm$0.7 & 63.0$\pm$0.9 & 60.7$\pm$0.4 & 60.4$\pm$0.6 & 58.6$\pm$0.9 \\
\rowcolor{cyan!8}
\B{LTDM (Ours)} & 67.2$\pm$0.2 & \B{71.6$\pm$0.1} & \B{75.0$\pm$0.1} & \B{66.1$\pm$0.1} & \B{70.0$\pm$0.1} & \B{71.6$\pm$0.2} & \B{65.0$\pm$0.1} & \B{68.4$\pm$0.1} & \B{70.3$\pm$0.1} & \B{63.1$\pm$0.1} & \B{66.0$\pm$0.1} & \B{67.2$\pm$0.2} \\

\midrule
Full Dataset & \multicolumn{3}{c|}{76.7$\pm$0.3} & \multicolumn{3}{c|}{69.8$\pm$0.3} & \multicolumn{3}{c|}{66.2$\pm$0.4} & \multicolumn{3}{c}{62.1$\pm$0.4} \\
\bottomrule
\end{tabularx}
}
\label{tab:cifar10}
\end{table*}

\begin{table*}[t]
\centering
\caption{Comparison on CIFAR-100-LT under different IF and IPC settings.}
\resizebox{\linewidth}{!}{
\begin{tabular}{l|ccc|ccc}
\toprule
\multirow{2}{*}{Dataset} &
\multicolumn{6}{c}{CIFAR-100-LT} \\
\cmidrule(lr){2-7}
& \multicolumn{3}{c|}{$\rho=$10} & \multicolumn{3}{c}{$\rho=$20} \\
\midrule
IPC & 10 & 20 & 50 & 10 & 20 & 50 \\
\midrule
Random & 14.2$\pm$0.6 & 21.7$\pm$0.6 & 32.1$\pm$0.6 & 15.0$\pm$0.3 & 21.6$\pm$0.5 & 30.5$\pm$0.5 \\
DC~\cite{dc_zhao} & 24.0$\pm$0.3 & 27.4$\pm$0.3 & 27.4$\pm$0.3 & 23.2$\pm$0.3 & 26.2$\pm$0.3 & 27.4$\pm$0.3 \\
MTT~\cite{mtt_cazenavette} & 14.3$\pm$0.1 & 16.7$\pm$0.2 & 13.8$\pm$0.2 & 12.6$\pm$0.3 & 15.0$\pm$0.2 & 10.6$\pm$0.5 \\
DATM~\cite{datm_guo} & 28.2$\pm$0.4 & 34.1$\pm$0.2 & 31.6$\pm$0.1 & 25.3$\pm$0.3 & 27.2$\pm$0.1 & 27.1$\pm$0.2 \\
LTDD~\cite{ltdd_zhao} & 31.5$\pm$0.2 & 37.5$\pm$0.4 & 40.0$\pm$0.1 & 31.4$\pm$0.5 & 35.1$\pm$0.4 & 37.0$\pm$0.7 \\
\midrule
DREAM~\cite{dream_liu} & 10.1$\pm$0.4 & 12.0$\pm$1.0 & 13.1$\pm$0.4 & 9.4$\pm$0.4 & 10.3$\pm$0.6 & 12.3$\pm$0.3 \\
DANCE$^\dagger$~\cite{dance_zhang} & 44.9$\pm$0.2 & 45.7$\pm$0.2 & 46.5$\pm$0.4 & 42.3$\pm$0.3 & 43.8$\pm$0.1 & 44.4$\pm$0.2 \\
\rowcolor{cyan!8}
\B{LTDM (Ours)$^\dagger$} & \B{45.0$\pm$0.1} & \B{47.6$\pm$0.1} & \B{48.8$\pm$0.1} & \B{43.2$\pm$0.1} & \B{45.2$\pm$0.2} & \B{46.2$\pm$0.2} \\
\midrule
Full Dataset & \multicolumn{3}{c|}{40.3$\pm$0.4} & \multicolumn{3}{c}{36.5$\pm$0.4} \\
\bottomrule
\end{tabular}
}
\label{tab:cifar100}
\end{table*}

\subsubsection{Imbalance-aware Collapse Suppression (ICS).}
At the beginning of distillation, synthetic samples are initialized from real data.
However, as the imbalance factor (IF) increases, the number of real samples in tail classes decreases and can become smaller than the target images-per-class (IPC), i.e., $N_c^{\text{R}} < \text{IPC}$.
In such cases, duplicating real samples to fill the shortage is inevitable, leading to clustered initial synthetic features.
Since the distribution matching objective in \cref{eq:dm} does not explicitly account for this intra-class feature collapse, this limitation is not properly addressed during optimization.
To resolve this problem, we apply ICS during the distillation stage.

First, after initializing with all available real samples, the remaining $(\text{IPC} - N^\text{R}_c)$ synthetic samples are generated via Mixup~\cite{mixup_zhang} between real samples of the same class to prevent duplicated initialization.
This encourages more diverse starting points in the feature space.
Furthermore, to suppress feature collapse, we introduce a weighted Real-to-Synthetic Contrastive (wRSC) loss:
\begin{equation}
\label{eq:wrsc}
\begin{aligned}
    & L_{\text{wRSC}}(c) = -\frac{\alpha_c}{N^\text{S}_c}\sum^{N^\text{S}_c}_i
    \log\frac{\sum_j z^{\text{SR}}_{ij}}{\sum_j z^{\text{SR}}_{ij} + \sum_{k\neq i} z^{\text{SS}}_{ik}}, \\
    & \text{where}\;\; z^{\text{SR}}_{ij} = \exp\!\Big(\tfrac{\hat{f}^\text{S}_i\cdot\hat{f}^\text{R}_j}{\tau}\Big),\;\;
    z^{\text{SS}}_{ik} = \exp\!\Big(\tfrac{\hat{f}^\text{S}_i\cdot\hat{f}^\text{S}_k}{\tau}\Big).
\end{aligned}
\end{equation}
$\hat{f}^\text{S}_i$ and $\hat{f}^\text{R}_j$ denote normalized synthetic and real feature, respectively.
The temperature parameter $\tau$ controls the sharpness of similarity scaling, and is set to 0.1 in all experiments.
The wRSC loss takes the form of a contrastive learning loss where all real features within the same class are treated as positives, while other synthetic features serve as negatives.
Under this formulation, synthetic features are encouraged to spread apart from one another within the distribution of real features.
To impose stronger collapse suppression on tail classes, we introduce a class-frequency-aware weight defined as:
\begin{equation}
\label{eq:weight_wrsc}
    \alpha_c = \frac{\log{N^\text{R}_\text{max}}-\log{N^\text{R}_c}}{\log{N^\text{R}_\text{max}}-\log{N^\text{R}_\text{min}}}.
\end{equation}
This logarithmic normalization maps class frequencies to a range of $[0,1]$, assigning larger weights to tail classes.
Consequently, the wRSC loss explicitly regularizes feature dispersion, mitigating collapse during optimization rather than only at initialization.

\subsubsection{Overall training objective.}
LTDM follows a stage-wise optimization framework in which different loss components are emphasized according to the training phase.
To unify the formulation while preserving stage-specific behaviors, we introduce a balancing coefficient $\beta \in [0,1]$.
In the pretraining stage, the objective is defined as:
\begin{equation}
\label{eq:pretrain_loss}
    L_\text{pretrain}(x,y) = \frac{1}{N^\text{R}}\sum_i L_\text{BS}(x_i,y_i;(1-\beta)).
\end{equation}
The total distillation loss combines the ES loss as the classification objective and the DM and wRSC losses as distribution matching objectives:
\begin{equation}
\label{eq:distill_loss}
\begin{aligned}
    L_\text{distill}(x,y,c) = {}& \frac{1}{N^\text{R}}\sum_i L_\text{ES}(x_i,y_i;\beta) \\
    & + \frac{1}{C}\sum_c L_\text{DM}(c) + \frac{\lambda}{C}\sum_c L_\text{wRSC}(c),
\end{aligned}
\end{equation}
where $\lambda$ controls the weight of the wRSC loss.
Here, a larger $\beta$ emphasizes Equalization Softmax, as suppressing classifier-induced bias is critical when optimizing synthetic features.
In practice, we set $\lambda=1.0$ and $\beta=0.7$, prioritizing bias suppression during distillation while retaining stability from the pretraining stage.
\section{Experiments}
\label{sec:exp}
\subsection{Experimental environment}
\subsubsection{Datasets.}
The experiments were conducted on CIFAR-10-LT, CIFAR-100-LT~\cite{cb_cui}, and Tiny-ImageNet-LT~\cite{tinyimagenet_le} under various imbalance factors (IFs) and images-per-class (IPC) settings following \citet{ltdd_zhao}.
The IF $\rho$ is defined as the ratio between the maximum and minimum number of training samples per class, i.e., $\rho=N^\text{R}_0 / N^\text{R}_{C-1}$, which represents the degree of class imbalance in the dataset.
We used the same training and evaluation samples as \citet{ltdd_zhao} to ensure a fair and consistent comparison.

\begin{table*}[t]
\centering
\caption{Comparison of performance on CIFAR-10-LT under various IF and IPC settings.}
\resizebox{\textwidth}{!}{
\begin{tabularx}{1.3\linewidth}{l|l|
                                >{\centering\arraybackslash}X
                                >{\centering\arraybackslash}X
                                >{\centering\arraybackslash}X|
                                >{\centering\arraybackslash}X
                                >{\centering\arraybackslash}X
                                >{\centering\arraybackslash}X|
                                >{\centering\arraybackslash}X
                                >{\centering\arraybackslash}X
                                >{\centering\arraybackslash}X}
\toprule
\multirow{2}{*}{Dataset} & \multirow{3}{*}{Backbone} & \multicolumn{9}{c}{CIFAR-10-LT} \\
\cmidrule(lr){3-11}
& & \multicolumn{3}{c|}{$\rho=$10} & \multicolumn{3}{c|}{$\rho=$50} & \multicolumn{3}{c}{$\rho=$100} \\
\cmidrule(lr){1-1}
\cmidrule(lr){3-11}
IPC & & 10 & 20 & 50 & 10 & 20 & 50 & 10 & 20 & 50 \\
\midrule
SRe2L~\cite{sre2l_yin} & \multirow{6}{*}{ResNet-18~\citeyearpar{resnet_he}} & 24.1$\pm$0.7 & -- & 40.4$\pm$0.6 & 23.3$\pm$1.9 & -- & 36.6$\pm$1.9 & 22.6$\pm$0.3 & -- & 34.6$\pm$1.4 \\
SRe2L+ADSA~\cite{adsa_jiang} & & 27.1$\pm$1.6 & -- & 47.1$\pm$0.1 & 25.0$\pm$0.2 & -- & 38.8$\pm$0.6 & 25.9$\pm$0.6 & -- & 45.3$\pm$0.7 \\
GVBSM~\cite{gvbsm_shao} & & 49.5$\pm$0.1 & -- & 58.2$\pm$0.2 & 33.8$\pm$0.3 & -- & 37.2$\pm$0.0 & 29.4$\pm$0.1 & -- & 30.9$\pm$0.0 \\
GVBSM+ADSA~\cite{adsa_jiang} & & 54.4$\pm$0.5 & -- & 64.7$\pm$0.0 & 45.8$\pm$0.1 & -- & 51.4$\pm$0.2 & 40.4$\pm$0.4 & -- & 46.9$\pm$0.2 \\
EDC~\cite{edc_shao} & & 69.9$\pm$0.7 & -- & 77.8$\pm$0.1 & 58.5$\pm$0.5 & -- & 65.6$\pm$0.3 & 50.9$\pm$0.5 & -- & 56.0$\pm$0.2 \\
EDC+ADSA~\cite{adsa_jiang} & & 73.2$\pm$0.4 & -- & 80.8$\pm$0.2 & 69.8$\pm$0.2 & -- & 76.4$\pm$0.4 & 68.7$\pm$0.3 & -- & 74.8$\pm$0.1 \\
\midrule
Uni-LTDD \cite{uniltdd_cui} & \multirow{2}{*}{ConvNet-3~\citeyearpar{convnet_gidaris}} & 63.6$\pm$0.5 & 68.3$\pm$0.2 & 74.1$\pm$0.2 & 62.9$\pm$0.2 & 67.3$\pm$0.3 & 70.6$\pm$0.1 & 62.7$\pm$0.1 & 66.4$\pm$0.2 & 68.8$\pm$0.4 \\
\cellcolor{cyan!8}LTDM (Ours) & & \cellcolor{cyan!8}67.2$\pm$0.2 & \cellcolor{cyan!8}71.6$\pm$0.1 & \cellcolor{cyan!8}75.0$\pm$0.1 & \cellcolor{cyan!8}66.1$\pm$0.1 & \cellcolor{cyan!8}70.0$\pm$0.1 & \cellcolor{cyan!8}71.6$\pm$0.2 & \cellcolor{cyan!8}65.0$\pm$0.1 & \cellcolor{cyan!8}68.4$\pm$0.1 & \cellcolor{cyan!8}70.3$\pm$0.1 \\

\bottomrule
\end{tabularx}
}
\label{tab:recent_cifar10}
\end{table*}

\begin{table}[t]
\centering
\caption{Comparison on Tiny-ImageNet-LT under different IF and IPC settings.}
\resizebox{\columnwidth}{!}{
\begin{tabular}{l|cccccc}
\toprule
\multirow{2}{*}{Dataset} &
\multicolumn{6}{c}{Tiny-ImageNet-LT} \\
\cmidrule(lr){2-7}
& \multicolumn{3}{c|}{$\rho=$10} & \multicolumn{3}{c}{$\rho=$20} \\
\midrule
IPC & 10 & 20 & 50 & 10 & 20 & 50 \\
\midrule
Random & 7.4$\pm$0.2 & 13.5$\pm$0.4 & 20.6$\pm$0.4 & 7.6$\pm$0.1 & 13.2$\pm$0.4 & 19.8$\pm$0.1 \\
DREAM~\citeyearpar{dream_liu} & 5.4$\pm$0.3 & 6.8$\pm$0.1 & 7.8$\pm$0.2 & 4.8$\pm$0.1 & 6.0$\pm$0.2 & 7.4$\pm$0.1 \\
DANCE$^\dagger$~\citeyearpar{dance_zhang} & 19.6$\pm$0.3 & 20.4$\pm$0.7 & 21.0$\pm$0.5 & 18.8$\pm$0.5 & 18.9$\pm$0.5 & 19.4$\pm$0.5 \\
\rowcolor{cyan!8}
\B{LTDM (Ours)$^\dagger$} & \B{20.3$\pm$0.3} & \B{20.7$\pm$0.2} & \B{22.2$\pm$0.3} & \B{19.1$\pm$0.3} & \B{20.4$\pm$0.1} & \B{21.8$\pm$0.2} \\
\midrule
Full Dataset & \multicolumn{3}{c|}{31.2$\pm$1.0} & \multicolumn{3}{c}{28.3$\pm$0.3} \\
\bottomrule
\end{tabular}
}
\label{tab:tinyimagenet}
\end{table}

\subsubsection{Implementation details.}
Following \citet{dance_zhang, ltdd_zhao}, we used ConvNet-3 and ConvNet-4~\cite{convnet_gidaris} as backbone networks in both training and evaluation for CIFAR-LT and Tiny-ImageNet-LT, respectively.
During pretraining, the model was trained for 60 epochs using the SGD optimizer with an initial learning rate of 0.01, which was decayed by a factor of 0.2 at the 40\textsuperscript{th} and 50\textsuperscript{th} epochs. 
For the distillation stage, synthetic data were optimized for 10K iterations with a learning rate set to 0.01 scaled by IPC. 
We adopted the multi-formation strategy widely employed in previous DM-based methods~\cite{m3d_zhang, dance_zhang, dsdm_li, ncfm_wang}, a prevalent data-augmentation technique also referred to as ``Factoring \& Upsampling''. 
In this strategy, each image space in $D^\text{S}$ is divided into $l \times l$ smaller regions, allowing multiple synthetic samples to be embedded within a single canvas and thereby enriching the diversity of condensed representations.
We used the factor parameter $l=2$ for all experiments.

\subsection{Main results}
\label{sec:results}
\subsubsection{Main benchmarks.}
\Cref{tab:cifar10} summarizes the results on CIFAR-10-LT, our main benchmark.
The upper block reports accuracies from the TM setup used in LTDD~\cite{ltdd_zhao} with a different initialization strategy for synthetic data, while the lower block shows results under the DM setting for fair comparison with prior work.
For evaluation, all models are trained from scratch ten times, and the average accuracy and standard deviation are reported.
The first notable observation is that DANCE~\cite{dance_zhang}, a recent DM-based method, achieves relatively high performance even under the long-tailed setting.
However, its performance gain diminishes as IPC increases, and accuracy drops sharply as IF grows.

Although LTDM occasionally underperforms DANCE under mild imbalance (low IF), its gains grow substantially with increasing IF and IPC, consistently widening the margin over competing methods.
Compared to LTDD, LTDM achieves improvements of more than 5\%p across various IF and IPC settings, highlighting its robustness under severe class imbalance.
Under extreme imbalance, the distilled synthetic data can even outperform training on the full long-tailed dataset, demonstrating the advantage of balanced synthetic data over large imbalanced data.

As shown in \cref{tab:cifar100}, this trend also holds on CIFAR-100-LT, with LTDM achieving consistent improvements across all IPC settings.

\subsubsection{Large-scale benchmark.}
To evaluate the scalability of our proposed method, we conduct experiments on a large-scale benchmark.
Tiny-ImageNet~\cite{tinyimagenet_le}, which contains 200 classes, is widely adopted for assessing the scalability of dataset distillation methods~\cite{dream_liu, dance_zhang}.
As shown in \cref{tab:tinyimagenet}, our method achieves improved performance over existing DM approaches in long-tailed settings.
We believe that further investigation into scalability under large-scale and highly imbalanced settings remains an important direction for future work.

\subsubsection{Comparison with recent methods.}
Recently, several studies have claimed to achieve superior performance in dataset distillation under long-tailed distributions.
In \cref{tab:recent_cifar10}, we compare our proposed method to ADSA~\cite{adsa_jiang} and Uni-LTDD~\cite{uniltdd_cui}.
Although ADSA offers notable gains as a plug-and-play module, differences in backbone configurations and dependency on base methods preclude a direct comparison with our method.
In contrast, Uni-LTDD operates by matching intermediate feature statistics within the feature extractor.
Since this approach does not strictly align with TM-based or DM-based frameworks, we excluded it from our main comparative study.
Nevertheless, LTDM consistently outperforms Uni-LTDD across various IF and IPC settings.

\begin{table}[t]
\centering
\caption{
Component-wise ablation study of LTDM. Both SBM and ICS consistently improve accuracy over the baseline, and combining all components yields the best result.
}
\label{tab:abl_components}

\renewcommand{\arraystretch}{1.1}

\begin{tabularx}{0.9\linewidth}{>{\centering\arraybackslash}X
                                >{\centering\arraybackslash}X
                                >{\centering\arraybackslash}X
                                >{\centering\arraybackslash}X
                                >{\centering\arraybackslash}X}
\toprule
\multicolumn{2}{c}{SBM} & \multicolumn{2}{c}{ICS} & \multirow{2}{*}{Acc (\%)} \\
\cmidrule(lr){1-4}
BS & ES & Aug. & wRSC & \\
\midrule
            &             &                &              & 66.6 \\
\checkmark  &             &                &              & 69.1 \\
            & \checkmark  &                &              & 69.7 \\
            &             & \checkmark     &              & 67.1 \\
            &             &                & \checkmark   & 67.4 \\
\midrule
\checkmark  & \checkmark  &                &              & 70.0 \\
            &             & \checkmark     & \checkmark   & 67.5 \\
\midrule
\rowcolor{cyan!8}
\checkmark  & \checkmark  & \checkmark     & \checkmark   & 70.3 \\
\bottomrule
\end{tabularx}
\end{table}

\subsection{Ablation studies}
We analyze LTDM from several perspectives, examining the contribution of each module and key design choices.
Unless otherwise specified, all ablations and analyses are conducted on CIFAR-10-LT~\cite{cifar_krizhevsky} with an IF of 100 and IPC of 50.

\subsubsection{Component ablation.}
\label{sec:comp_ablation}
\Cref{tab:abl_components} decomposes SBM and ICS into their individual components.
Within SBM, BS and ES each improve accuracy by more than 2.5\%p over the vanilla baseline (66.6\%), and ES alone is more effective than BS alone, as it directly alleviates bias during synthetic feature updates.
Combining BS and ES yields a further gain, indicating that correcting bias in both stages is complementary.
Within ICS, augmented initialization and the wRSC loss each provide modest but consistent gains, and ICS alone improves accuracy by about 1\%p over the baseline.
Integrating full SBM and ICS achieves the best accuracy of 70.3\%.

\subsubsection{Balancing coefficient $\beta$.}
Although both BS and ES are derived from logit adjustment, they serve fundamentally different roles across stages.
BS aims to correct imbalance-induced bias during classifier learning, whereas ES suppresses the influence of the classifier bias on synthetic feature updates.

\begin{figure}[!t]
\centering
\includegraphics[width=0.95\linewidth]{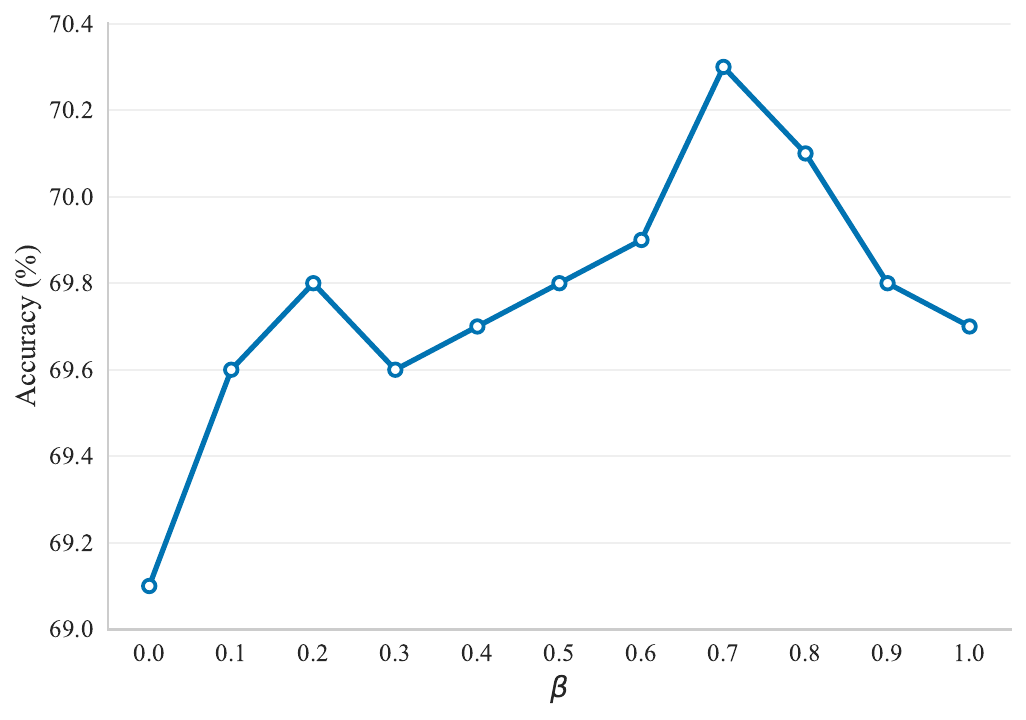}
\caption{Effect of the balancing coefficient $\beta$ on model performance on CIFAR-10-LT (IF=100, IPC=50). The best accuracy is achieved around $\beta = 0.7$.}
\label{fig:abl_beta}
\end{figure}

The balancing coefficient $\beta$ controls the trade-off between bias correction in the pretraining stage and bias suppression in the distillation stage.
If $\beta$ is too small, insufficient emphasis is placed on ES, allowing classifier bias to propagate into synthetic feature optimization.
Conversely, an excessively large $\beta$ may weaken the stabilization effect of BS during pretraining.
Hence, properly selecting $\beta$ is essential to achieving optimal bias control across stages.
We analyze the sensitivity of $\beta$ in \cref{fig:abl_beta}.
Performance improves as $\beta$ increases up to $0.7$ and degrades beyond it, consistent with the weakened effect of BS during pretraining.

\begin{table}[t]
\centering
\caption{Ablation results on the (a) temperature parameter $\tau$ and (b) weighting parameter $\lambda$ on CIFAR-10-LT (IF=100, IPC=50).}
\setlength{\tabcolsep}{4pt}
\renewcommand{\arraystretch}{1.05}
\begin{tabular}{lc|@{\hspace{4mm}}lc}
\toprule
\multicolumn{2}{c|@{\hspace{4mm}}}{(a) Temperature parameter} &
\multicolumn{2}{c}{(b) Weighting parameter} \\
\midrule
$\tau$ & LTDM &
$\lambda$ & LTDM \\
\midrule
0.05            & 70.2      & 0.1               & 69.8 \\
\cellcolor{cyan!8}\B{0.1 (Ours)}  & \cellcolor{cyan!8}\B{70.3}  & 0.5               & 70.1 \\
0.5             & 70.1      & \cellcolor{cyan!8}\B{1.0 (Ours)}    & \cellcolor{cyan!8}\B{70.3} \\
1.0             & 69.9      & 1.5               & 70.0 \\
2.0             & 69.9      & 2.0               & 69.9 \\
\bottomrule
\end{tabular}%
\label{tab:params_ablation}
\end{table}

\subsubsection{Temperature parameter $\tau$.}
We conduct an ablation study on the effect of the temperature parameter $\tau$ in \cref{eq:wrsc}, which scales the cosine similarity between feature vectors in the wRSC loss.
$\tau$ regulates the sharpness of the distribution.

In \cref{tab:params_ablation} (a), we observe that $\tau = 0.1$ provides the optimal balance for feature alignment.
A smaller $\tau$ makes the loss overly sensitive to individual real samples, potentially leading to overfitting, whereas a larger $\tau$ results in an excessively smooth distribution that fails to provide sufficient discriminative signals to suppress feature collapse in tail classes.

\subsubsection{Weighting parameter $\lambda$.}
We evaluate the impact of the weighting parameter $\lambda$ in \cref{eq:distill_loss}.
\Cref{tab:params_ablation} (b) shows that $\lambda = 1.0$ achieves the best accuracy, suggesting that an equal weight between the baseline distillation objectives and our feature-level regularization is optimal.
When $\lambda < 1.0$, the performance degrades because the regularization is insufficient to effectively suppress feature collapse in tail classes.
Conversely, for $\lambda > 1.0$, the accuracy decreases as the total loss overemphasizes local contrastive relationships.
This excessive constraint can potentially over-regularize the synthetic feature space, thereby hindering the model's ability to satisfy the global distribution matching of $L_{\text{DM}}$.

\subsection{Analysis}
We further provide quantitative and qualitative analyses of how LTDM improves distribution matching and generalization in long-tailed settings.

\begin{table}[t]
\centering
\caption{Class-wise accuracy comparison across methods. LTDM maintains competitive performance on head classes while significantly improving accuracy on tail classes. The experiments are conducted on IF$=$100 and IPC$=$50.}
\label{tab:cls_acc}
\resizebox{\columnwidth}{!}{
\begin{tabular}{lcccccccccc}
\toprule
Method & cls0 & cls1 & cls2 & cls3 & cls4 & cls5 & cls6 & cls7 & cls8 & cls9 \\
\midrule
DATM~\citeyearpar{datm_guo} & \B{78.1} & 86.3 & 58.8 & \B{60.0} & 57.4 & 38.5 & 51.7 & 31.3 & 22.2 & 0.0 \\
LTDD~\citeyearpar{ltdd_zhao} & 76.8 & \underline{91.4} & 58.1 & 53.5 & 59.6 & \underline{53.8} & \underline{75.9} & \B{68.8} & 55.6 & 20.0 \\
\midrule
DANCE$^\dagger$~\citeyearpar{dance_zhang} & 77.2 & \B{95.7} & \underline{64.2} & 51.4 & \underline{69.8} & 47.6 & 66.5 & 59.5 & \underline{76.1} & 27.5 \\
\rowcolor{cyan!8}
LTDM$^\dagger$ & \underline{77.9} & 87.0 & \B{64.9} & \underline{55.6} & \B{70.1} & \B{58.6} & \B{79.3} & \underline{67.2} & \B{79.0} & \B{64.1} \\
\bottomrule
\end{tabular}
}
\end{table}

\begin{figure}[t]
    \centering
    \includegraphics[width=0.95\linewidth]{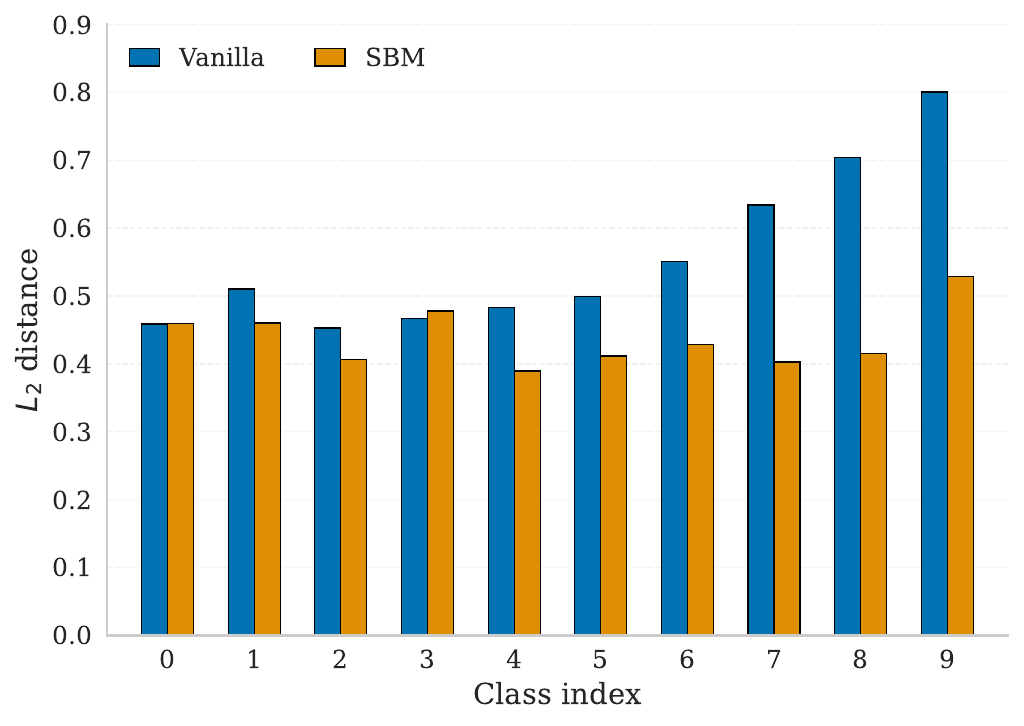}
    \caption{Class-wise distances between real and synthetic feature centroids under different stage-wise loss configurations. Classes are ordered by decreasing frequency (class 0: head, class 9: tail).}
    \label{fig:syn_real_dist}
\end{figure}

\subsubsection{Class-wise accuracy on CIFAR-10-LT.}
In addressing model bias caused by data imbalance, two key objectives are to improve overall performance and to mitigate class-wise performance disparity.
We compare the class-wise accuracies in \cref{tab:cls_acc} to assess whether our method effectively balances performance across classes.

LTDM achieves competitive performance on head classes compared to existing methods, while outperforming previous LTDD method~\cite{ltdd_zhao} on tail classes.
Notably, on class 9, LTDM attains an improvement of approximately 44\%p over LTDD.

\subsubsection{Real-synthetic feature alignment.}
\Cref{fig:syn_real_dist} presents the class-wise distances between the centroids of real and synthetic feature distributions under different training strategies.

When only the standard CE loss is used for both stages in dataset distillation, the real–synthetic centroid distance increases as class frequency decreases.
This frequency-dependent mismatch suggests that imbalance-induced bias propagates into the distillation step, preventing proper alignment between synthetic and real feature distributions.

In contrast, SBM achieves nearly uniform real–synthetic centroid distances across classes.
The BS loss counters imbalance-induced gradient bias to keep real features from the decision boundary during pretraining, while the ES loss suppresses the effect of biased classifier weights during distillation.
Through this stage-wise bias control, synthetic features align with the intrinsic structure of the real feature distribution rather than classifier-dominated directions, resulting in consistent alignment even for tail classes.

\begin{figure}[!t]
\centering
\begin{minipage}[t]{0.48\linewidth}
    \centering
    \includegraphics[width=\linewidth]{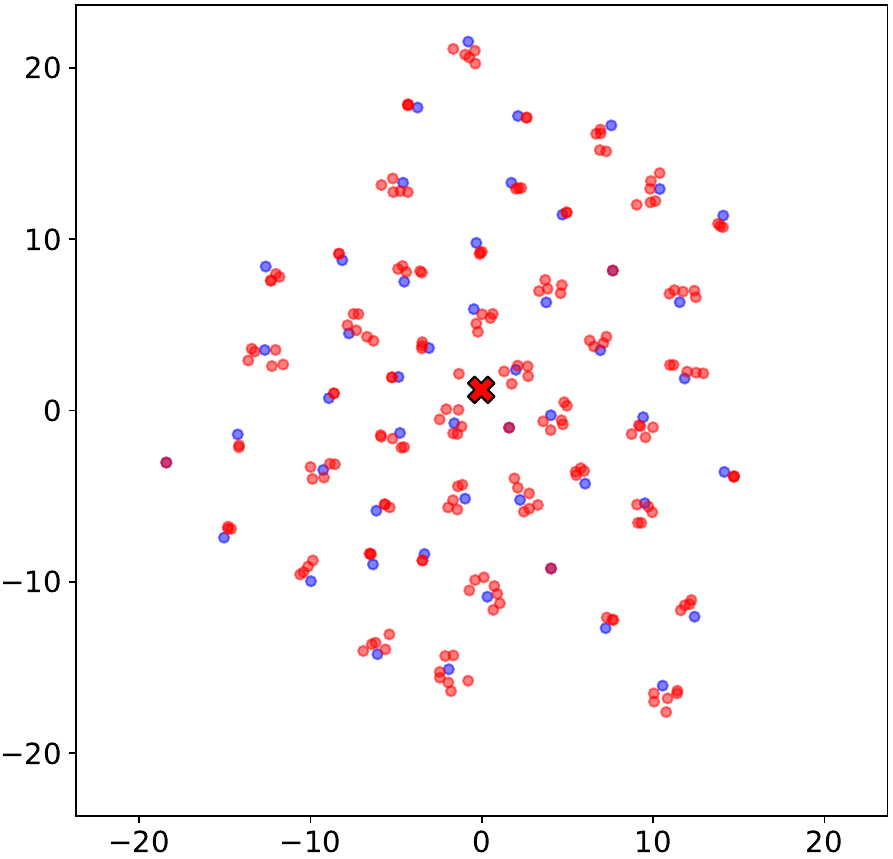}
    \subcaption{SBM}
    \label{fig:feat_dist_before}
\end{minipage}
\hfill
\begin{minipage}[t]{0.48\linewidth}
    \centering
    \includegraphics[width=\linewidth]{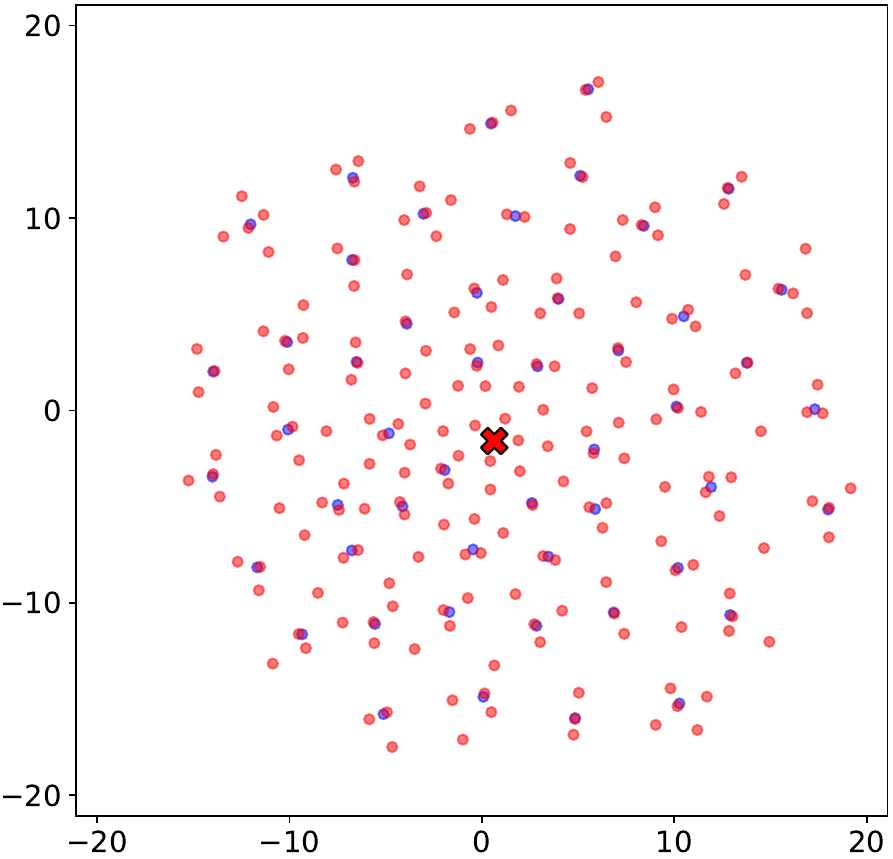}
    \subcaption{SBM with ICS}
    \label{fig:feat_dist_after}
\end{minipage}
\caption{t-SNE visualization of real and synthetic feature distributions for a tail class, comparing SBM and SBM with ICS. Blue and red dots denote the real and synthetic features, respectively, and cross represents the centroid.}
\label{fig:feat_dist}
\end{figure}

\begin{figure}[t]
    \centering
    \includegraphics[width=0.95\linewidth]{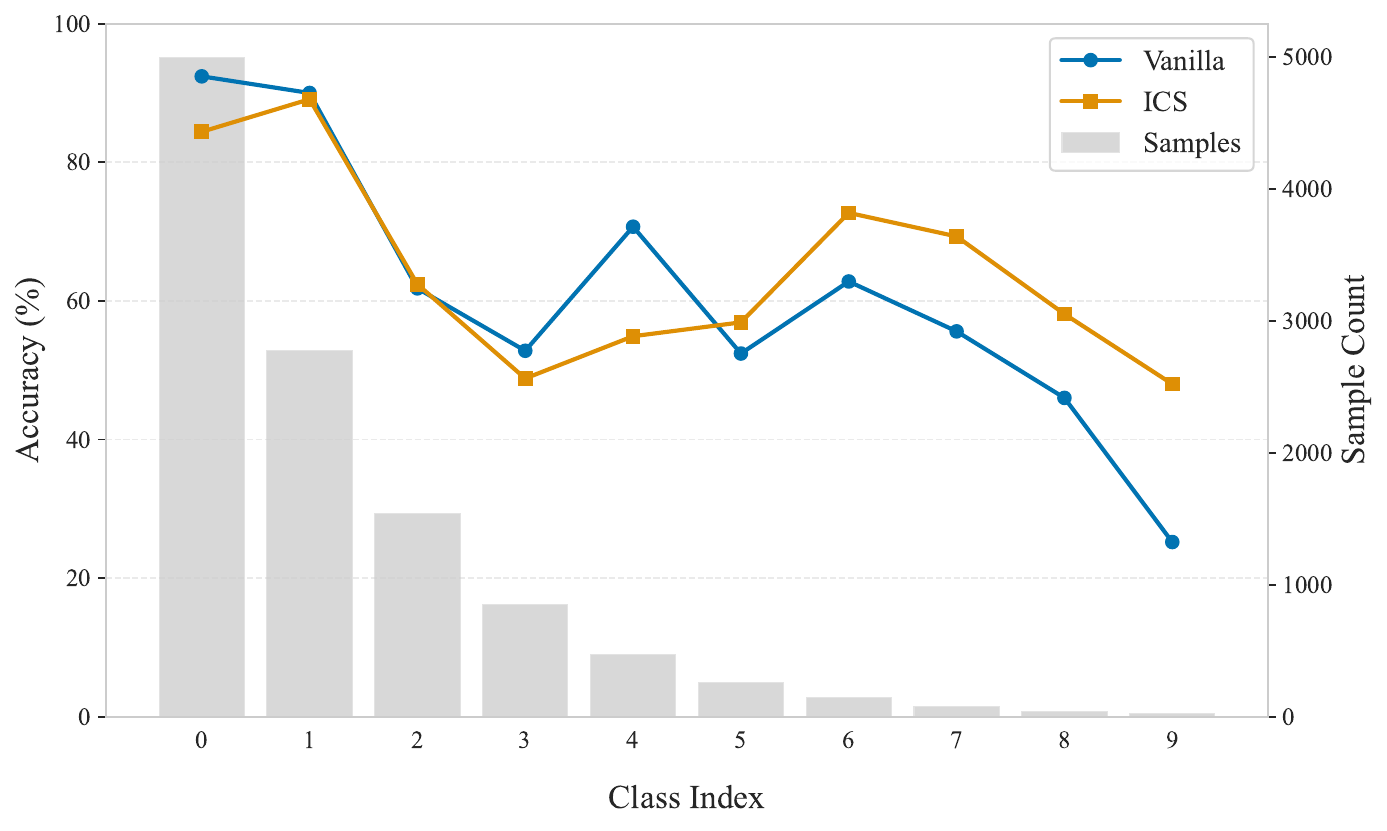}
    \caption{Sample counts and accuracies across class indices. The bars represent the number of samples per class, and the lines indicate the corresponding classification accuracies. Results are evaluated on CIFAR-10-LT (IF=200, IPC=50).}
    \label{fig:ics_classwise}
\end{figure}

\subsubsection{Synthetic feature collapse mitigation.}
\Cref{fig:feat_dist} highlights the effect of ICS through t-SNE visualizations of real and synthetic feature distributions for tail classes.
With SBM alone, the centroids of synthetic features are well aligned with those of real features.
However, multiple synthetic samples tend to cluster around a limited subset of real samples, resulting in partial feature collapse within the class.
When ICS is added, the synthetic features spread more evenly over the real feature distribution while preserving the centroid alignment, and thus better reflect the intra-class variability of real features.

\Cref{fig:ics_classwise} compares the class-wise accuracy of the vanilla model and the model with ICS.
The results demonstrate that ICS effectively mitigates performance degradation in tail classes, achieving a substantial accuracy gain in classes where data scarcity is most severe.
Together with \cref{fig:feat_dist}, this result suggests that suppressing intra-class collapse contributes to these gains.


\begin{table}[t]
\centering
\caption{Cross-architecture evaluation on CIFAR-10-LT. Models trained on the
synthetic data generated by LTDM achieve consistently strong performance across different architectures, indicating good generalization ability.}
\resizebox{\columnwidth}{!}{
\begin{tabular}{lcccc}
\toprule
Method & ConvNet & ResNet-18 & VGG-11 & AlexNet \\
\midrule
Random$^\dagger$ & 52.0 & 49.2 & 47.8 & 47.2 \\
MTT~\citeyearpar{mtt_cazenavette} & 49.1 & 42.9 & 42.3 & 40.0 \\
DATM~\citeyearpar{datm_guo} & 44.4 & 42.4 & 42.2 & 44.9 \\
LTDD~\citeyearpar{ltdd_zhao} & 64.7 & 60.0 & 55.5 & 53.2 \\
\midrule
DANCE$^\dagger$~\citeyearpar{dance_zhang} & 63.6 & 58.0 & 60.7 & 62.7 \\
\rowcolor{cyan!8}
LTDM$^\dagger$ & \B{70.3} & \B{68.1} & \B{71.0} & \B{70.1} \\
\bottomrule
\end{tabular}
}
\label{tab:cross_arch}
\end{table}

\subsubsection{Cross-architecture evaluation.}
To evaluate the generalization ability of the distilled synthetic data, we train and test architectures not used during distillation, including ResNet-18~\cite{resnet_he}, VGG-11~\cite{vggnet_simonyan}, and AlexNet~\cite{alexnet_krizhevsky}.
We observe that the distilled data from distribution matching contains sufficient information for these unseen architectures to achieve high classification accuracy.
Furthermore, our proposed method mitigates the performance degradation caused by data imbalance and achieves the best results across all classification models.
\Cref{tab:cross_arch} reports the cross-architecture evaluation results.

\begin{table}[t]
\centering
\caption{Runtime and memory comparison between the trajectory matching method (LTDD) and the proposed distribution matching method (LTDM). LTDM significantly reduces runtime and memory consumption while achieving superior performance.}
\label{tab:efficiency}
\begin{tabularx}{\columnwidth}{l
                                >{\centering\arraybackslash}X
                                >{\centering\arraybackslash}X
                                >{\centering\arraybackslash}X}
\toprule
\multirow{2}{*}{{Method}} 
& \multicolumn{2}{c}{Runtime} 
& \multirow{2}{*}{Memory} \\
\cmidrule(lr){2-3} 
& {Pretrain} & {Distill} &  \\
\midrule
LTDD~\citeyearpar{ltdd_zhao}       & 8h 57m & 45h 4m & 14.40GB \\
\rowcolor{cyan!8}
LTDM                        & \B{3m} & \B{3h 59m} & \B{1.29GB}  \\
\bottomrule
\end{tabularx}
\end{table}

\subsubsection{Computational efficiency.}
A notable advantage of DM-based methods over TM-based approaches lies in their computational efficiency.
LTDD~\cite{ltdd_zhao} requires periodically saving model checkpoints during pretraining and repeatedly loading them to train a student model that follows the stored trajectories.
As a result, it suffers from prolonged runtime and substantial storage requirements due to its large number of saved parameters.

\Cref{tab:efficiency} compares the runtime and memory consumption of LTDD and LTDM.
Since LTDM uses only the final pretrained model parameters directly for distillation, it achieves a 13.5$\times$ speedup in runtime while requiring less than one-tenth of the GPU memory.
Despite this improved efficiency, LTDM achieves superior performance over LTDD.

\begin{figure}
    \centering
    \includegraphics[width=0.9\linewidth]{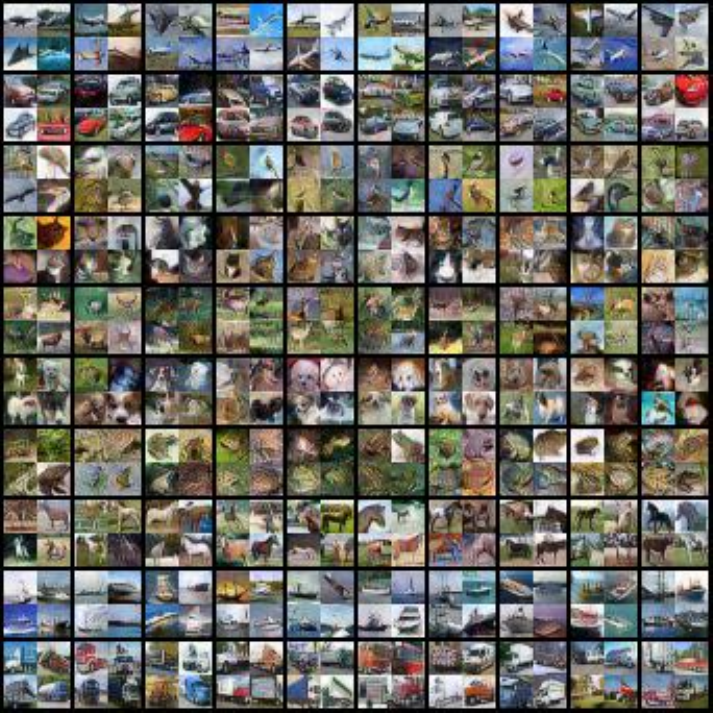}
    \caption{Visualization of the distilled synthetic images on CIFAR-10-LT (IF=100, IPC=10).}
    \label{fig:syn_images}
\end{figure}

\subsubsection{Visualization.}
\Cref{fig:syn_images} shows the synthetic images generated by our proposed method.
Since these images are initialized from real data, the overall object shapes are well preserved.
Nonetheless, noticeable texture variations arise as a result of gradient-based updates.

\section{Conclusion}
\label{sec:conclusion}
In this work, we presented the first systematic study of long-tailed dataset distillation under the DM framework.
We identified two critical challenges in this setting: imbalance-induced bias propagated across stages and synthetic feature collapse in tail classes.
To address these issues, we proposed LTDM, which incorporates Stage-wise Bias Mitigation (SBM) to suppress bias during both pretraining and distillation, and Imbalance-aware Collapse Suppression (ICS) to prevent collapse among synthetic features.
Extensive experiments on various long-tailed benchmarks demonstrate that LTDM improves performance in most settings, particularly under severe imbalance, while significantly reducing runtime and memory overhead compared to TM-based approaches.
These findings highlight the importance of imbalance-aware design for reliable long-tailed dataset distillation.

\bibliography{aaai2027}

\end{document}